\documentclass[letterpaper]{article} 
\usepackage[preprint]{aaai2027}  
\usepackage[hyphens]{url}  
\usepackage{graphicx} 
\usepackage{natbib}  
\usepackage{caption} 
\usepackage{algorithm}
\usepackage{algorithmic}

\usepackage{newfloat}
\usepackage{listings}
\DeclareCaptionStyle{ruled}{labelfont=normalfont,labelsep=colon,strut=off} 
\floatstyle{ruled}
\newfloat{listing}{tb}{lst}{}
\floatname{listing}{Listing}

\usepackage{booktabs}
\usepackage{amsmath}
\usepackage{amssymb}

\newif\ifarxiv
\arxivtrue
\newcommand{\extref}[1]{\ifarxiv #1\else the extended version~\citep{khan2026rnparxiv}\fi}
\newcommand{\Extref}[1]{\ifarxiv #1\else The extended version~\citep{khan2026rnparxiv}\fi}

\title{Reinforced Neural Processes: Learning Memory Policies for Efficient Sequential Prediction}
\author{
    Nibraas Khan\textsuperscript{\rm 1,2}\thanks{This work was performed while N. Khan was an intern at MERL.},
    Gordon Wichern\textsuperscript{\rm 1},
    Christopher Laughman\textsuperscript{\rm 1}
}
\affiliations{
    \textsuperscript{\rm 1}Mitsubishi Electric Research Laboratories (MERL), Cambridge, MA, USA\\
    \textsuperscript{\rm 2}Vanderbilt University, Nashville, TN, USA\\
    Correspondence to: Gordon Wichern (wichern@merl.com)
}

\begin{document}

\maketitle

\begin{abstract}
    Neural Processes (NPs) provide a lightweight framework for uncertainty-aware regression by conditioning predictions on a compact context set of observed input-output examples in settings such as meta-regression, Bayesian optimization, and spatiotemporal prediction. In continuous learning settings, however, context selection becomes an online memory problem: as new observations arrive, which examples should be retained? Since retaining every observation is intractable, bounded-memory implementations rely on fixed heuristics such as sliding windows, reservoir sampling, or surprise thresholds, each encoding a static memory prior. We introduce \textbf{Reinforced Neural Processes (RNP)}, a backbone-agnostic memory framework that pairs a tiered context buffer with a gated two-branch encoder and learns an insertion/eviction policy from the model's own predictive signal: the downstream log-likelihood induced by each memory action relative to its counterfactual alternative. We instantiate RNP on attention (R-ANP) and convolutional (R-ConvCNP) backbones and evaluate on four streaming benchmarks (delay-differential systems, regime-switching streams, abrupt-MNIST, and a wearable energy-expenditure dataset) across varying memory budgets. The best RNP variant attains the highest likelihood in 27 of 32 settings.
\end{abstract}


\section{Introduction}
\label{sec:introduction}

Neural Processes (NPs) are a family of conditional models that learn distributions over functions from examples \citep{garnelo2018conditional,garnelo2018neural}. Given a small context set of observed input-output pairs, an NP predicts outputs at new query inputs by producing a distribution rather than a single point estimate. This makes NPs useful in settings where predictions from limited observations guide downstream decisions, including Bayesian optimization, active learning, spatiotemporal prediction, and risk-aware control. They are also a natural fit for time-series forecasting when uncertainty estimation matters: forecasts may inform monitoring, control, or intervention decisions, and the model must indicate when limited or shifting observations make its predictions unreliable. Unlike models that must be fine-tuned for each new task, an NP can adapt in a single forward pass by changing its context set. The combination of fast adaptation and calibrated uncertainty makes NPs attractive for continuous learning problems, where observations arrive sequentially as a stream and predictions must be updated as conditions change.

A vanilla NP applied to a stream needs only one extra ingredient: a way of choosing which past observations its context should currently contain. Offline meta-learning never has to ask this, because every episode is handed a freshly sampled context. Online, the buffer is bounded, so each admission of a new point forces the eviction of an old one, and those choices compound along the rest of the stream. The implementation default is a fixed heuristic (sliding window, reservoir sampling \citep{vitter1985random}, surprise threshold), each encoding a single static prior. The right answer generally depends on the system, the prediction horizon, and where in the stream we are. It is a moving target that calls for a moving strategy.

The NP is already equipped to grade memory states for itself. After every step the network produces a calibrated predictive distribution over the next several observations; the log-likelihood of those observations as they arrive is a real-valued, noisy, naturally delayed signal that scores how well the current memory served the prediction. The signal requires no labels, no simulator, and no auxiliary reward model, since the stream produces it automatically and it is grounded in the process the model is trying to learn. Treating the signal as a reward turns online context curation into a reinforcement-learning problem, with the underlying NP serving as both the policy's environment and the source of its training signal.

\textbf{Reinforced Neural Processes (RNP)} implements this idea in three backbone-agnostic pieces. (i) A tiered memory buffer split into a recent FIFO queue and a curated exemplar bank. (ii) A gated two-branch encoder that runs the underlying NP in parallel over the two tiers and fuses them per query through a learned gate; this is the only architectural change we make to the backbone. (iii) A Proximal Policy Optimization (PPO)-trained insertion/eviction policy on the action-relative lookahead predictive log-likelihood, defined as the difference between how the future observations would have been predicted under the chosen memory action and under the counterfactual alternative, summed across a set of lookahead offsets so that the reward reflects both short- and long-range consequences of a memory decision. Subtracting the counterfactual cancels terms common to both memories, such as noise in the shared future observations, reducing the variance of the memory-decision credit. We instantiate RNP on attention-based ANP \citep{kim2019attentive} and translation-equivariant ConvCNP \citep{gordon2019convolutional}; the same algorithm, state features, and reward train both.

\paragraph{Contributions.}
\begin{itemize}
  \item We frame online context curation in NPs as a reinforcement learning problem with the action-relative lookahead predictive log-likelihood as the reward, using the counterfactual subtraction to reduce the variance contributed by backbone ability and stream noise.
  \item We introduce RNP, a backbone-agnostic algorithm pairing a tiered memory buffer, a gated two-branch encoder, and a PPO-trained insertion/eviction policy that uses the backbone's own embeddings.
  \item  We evaluate RNP across four streaming benchmarks at memory budgets $K \in \{16, 32, 64, 128\}$, including delay-differential and chaotic streams, abrupt regime-switching streams, abrupt-MNIST image completion, and wearable energy-expenditure data, and show that the best RNP variant attains the lowest mean Negative Log-Likelihood (NLL) in 27 of 32 benchmark--budget settings.
\end{itemize}

\section{Related Work}
\label{sec:related}

\paragraph{Neural Processes.}
Conditional NPs \citep{garnelo2018conditional} and stochastic NPs \citep{garnelo2018neural} introduced amortized meta-learning with explicit context aggregation. Subsequent work has improved expressivity: attention \citep{kim2019attentive}; convolutions and translation equivariance \citep{gordon2019convolutional,foong2020meta}; equivariance to other group actions \citep{ashman2024approximately}; Gaussian NPs \citep{bruinsma2021gaussian}; bootstrap NPs \citep{lee2020bootstrapping}; training objectives \citep{le2018empirical}; transformer-style sequence-modeling alternatives \citep{nguyen2022transformer,muller2023pfns4bo}; practical and autoregressive variants \citep{bruinsma2023autoregressive}; spectral convolutional variants \citep{mohseni2026spectral}; and task-specific applications such as planning with attentive NPs \citep{jain2025learning}. All of these works assume that the context set is given.

\paragraph{Streaming and online deployment.}
Prediction in streams whose distribution shifts during deployment is studied under concept drift \citep{gama2014survey,hoi2021online} and test-time adaptation \citep{wang2020tent}. NP work has largely considered offline meta-learning rather than streams whose context evolves under deployment; our setting sits in this gap.

\paragraph{Memory and context selection.}
Practical baselines for online context selection are simple heuristics: sliding windows, reservoir sampling \citep{vitter1985random}, and surprise- or uncertainty-thresholded retention. Each encodes a fixed prior and does not couple the retention rule to the downstream task. The same question is asked in continual learning (what to keep in a bounded rehearsal buffer) and addressed by gradient-conflict criteria \citep{lopez2017gradient}, prototype rehearsal \citep{rebuffi2017icarl}, maximally-interfered retrieval \citep{aljundi2019online}, prioritised experience replay \citep{schaul2015prioritized,mnih2015human}, and external memory networks \citep{santoro2016meta}. InfoRS \citep{sun2022information} and OCS \citep{yoon2021online} learn model-informed online selectors and NPCL \citep{jha2023npcl} applies NPs to continual learning, but none trains selection from the backbone's predictive likelihood. Closer to our setting, Meta-Continual Learning with Neural Process (MCLNP) \citep{wang2022uncertainty} pairs a latent ConvCNP encoder with a coreset-style KL term against past observations. Our framework differs in that the ``buffer'' \emph{is} the model's predictive context, so curation directly changes the distribution against which we train the selector, and the selector itself is learned. We include reservoir-sampling, surprise-threshold, and NP variants as direct baselines.

\paragraph{Reinforcement learning for memory decisions.}
Because keep/insert and eviction are discrete, we learn them with RL rather than soft or straight-through top-$k$ relaxations, which would train on soft memories or biased gradients over payoffs delayed by up to 1024 steps. RL needs a reward, and in a deployed stream there is no labeller to supply one \citep{dulac2021challenges}. We take the reward from the backbone itself: the next observations of the stream score each memory decision through the model's own predictive log-likelihood. The state and reward reuse the backbone's existing embeddings and likelihood, so RNP needs no separate reward model. We optimise with PPO \citep{schulman2017proximal} and Generalized Advantage Estimation (GAE) \citep{schulman2015high}.

\begin{figure*}[t]
\centering
\includegraphics[width=0.70\textwidth]{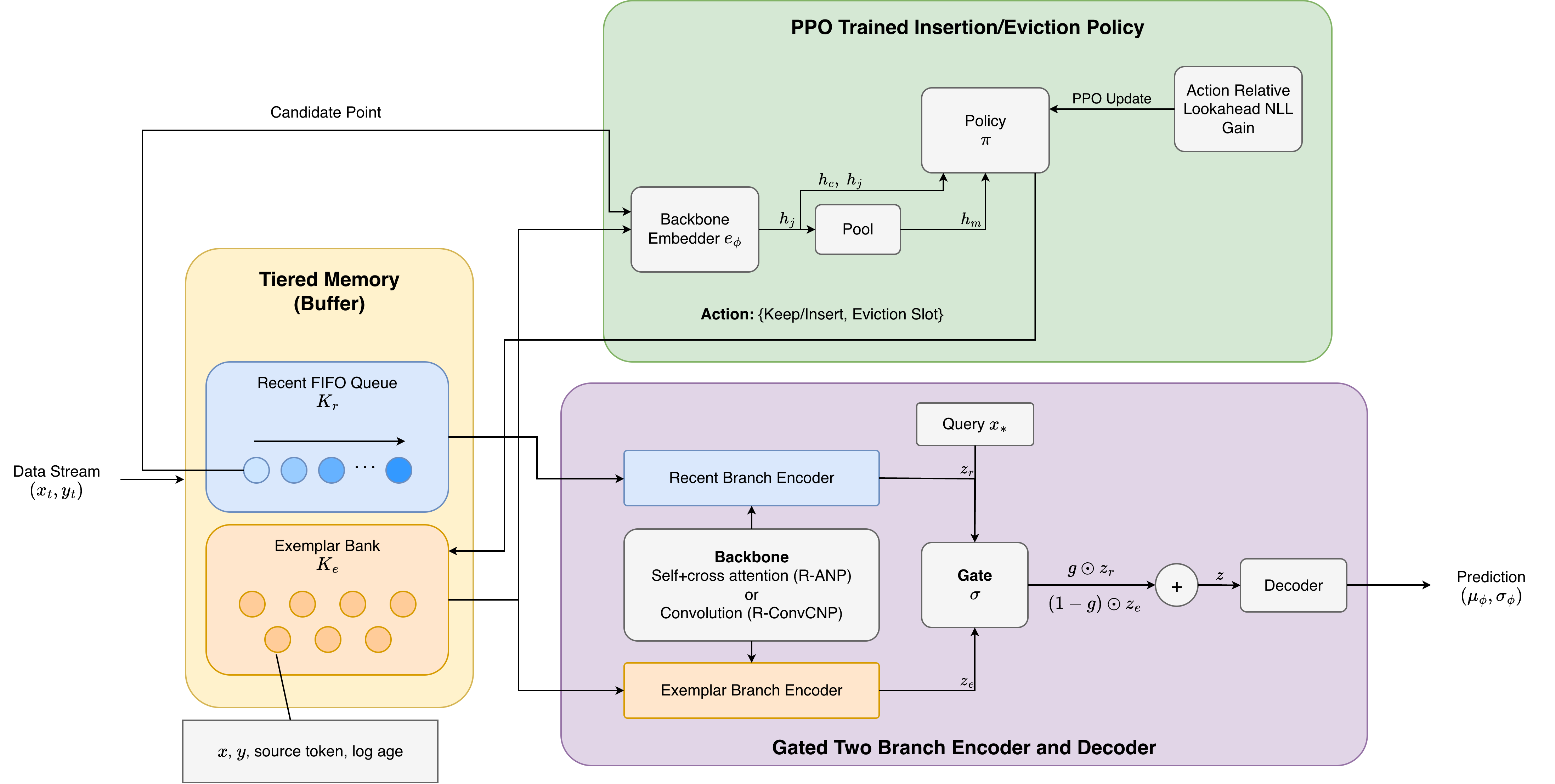}
\caption{\textbf{Reinforced Neural Process.} A recent FIFO queue and a learned exemplar bank feed two gated backbone branches (attention for R-ANP, 1-D convolution for R-ConvCNP). A PPO policy reads the candidate, memory-summary, and slot embeddings with log-ages and chooses keep/insert and the slot to evict, rewarded by the action-relative lookahead log-likelihood gain.}
\label{fig:architecture}
\end{figure*}

\section{Method}
\label{sec:method}

\subsection{Neural Process preliminaries}
\label{sec:method:np-prelim}

An NP receives a context set $\mathcal{C}=\{(x_i,y_i)\}_{i=1}^{|\mathcal{C}|}$ of observed input-output pairs, with $x_i\in\mathbb{R}^{D_x}$ and $y_i\in\mathbb{R}^{D_y}$, and returns a predictive distribution over the output $y_*$ at a target input $x_*$ rather than a single point estimate. An NP with learnable parameters $\phi$ encodes each observed pair into a feature vector,
\begin{equation}
    h_i = e_\phi(x_i,y_i),
    \label{eq:point-encoder}
\end{equation}
aggregates the encoded features into a query-level context representation $z_* = A_\phi(\{h_i\}, x_*)$, and decodes $(x_*, z_*)$ into the parameters of a Gaussian predictive head with diagonal covariance,
\begin{equation}
    p_\phi(y_* \mid x_*;\mathcal{C})
    =
    \mathcal{N}\!\left(
        y_* \mid
        \mu_*,
        \operatorname{diag}\!\left(\sigma^2_*\right)
    \right),
    \label{eq:np-pred}
\end{equation}
where $\mu_*$ is the predicted mean vector and $\sigma_*$ the predicted standard-deviation vector. The aggregator is where NP variants differ: permutation-invariant pooling for CNP and NP, self- and cross-attention for ANP, and SetConv plus convolution for ConvCNP. We write $f_\phi$ for the full NP backbone: given a context set and a target input, it returns the predictive Gaussian parameters. \Extref{Appendix~\ref{app:np-prelim}} gives the component-wise definitions.

\subsection{Problem setup}
\label{sec:method:problem}

We consider an online stream of observations $\mathcal{S}=\{(x_t,y_t)\}_{t\ge 1}$. The subscript $t$ denotes arrival time: at step $t$, the pair $(x_t,y_t)$ is revealed, with $x_t\in\mathbb{R}^{D_x}$ and $y_t\in\mathbb{R}^{D_y}$. The stream may be non-stationary, so the predictive relationship between inputs and outputs can change over time. At step $t$, the model has observed the prefix $\{(x_i,y_i)\}_{i\le t}$, but cannot retain all past observations as NP context.

We denote the stored context at time $t$ by
\begin{equation}
    \mathcal{M}_t = \{(x_i,y_i): i\in I_t\}.
    \label{eq:memory-set}
\end{equation}
Here $I_t\subseteq\{1,\ldots,t\}$ indexes the observations currently stored in memory. The memory has capacity $K$, meaning that $|\mathcal{M}_t|\le K$; this is the maximum number of observations that can be supplied to the NP backbone as context.

The current memory $\mathcal{M}_t$ is supplied to the NP backbone $f_\phi$ as its context. For any future offset $\delta>0$, let
\[
    (\mu_{t,\delta},\sigma_{t,\delta})
    =
    f_\phi(\mathcal{M}_t, x_{t+\delta}).
\]
The corresponding predictive distribution is
\begin{equation}
    p_\phi(y_{t+\delta}\mid x_{t+\delta};\mathcal{M}_t)
    =
    \mathcal{N}\!\left(
        y_{t+\delta}\mid
        \mu_{t,\delta},
        \operatorname{diag}(\sigma^2_{t,\delta})
    \right).
    \label{eq:stream-pred}
\end{equation}

The learning problem is to update $\mathcal{M}_t$ online. Context selection is a sequential decision problem: each update changes the context used by the NP, and its quality is revealed only through future observations. RNP treats this keep/insert decision as the action of a policy trained on whether its choices improve predictive likelihood on subsequent observations (Figure~\ref{fig:architecture}).

\subsection{Tiered memory buffer}
\label{sec:method:memory}

The stored context $\mathcal{M}_t$ from Eq.~\ref{eq:memory-set} is the context set supplied to the NP backbone at time $t$. RNP organizes this context as a two-tier buffer,
\begin{equation}
    \mathcal{M}_t = \mathcal{R}_t \cup \mathcal{E}_t .
    \label{eq:memory-partition}
\end{equation}
The recent tier $\mathcal{R}_t$ has capacity $K_r$, the exemplar tier $\mathcal{E}_t$ has capacity $K_e$, and the total memory budget is $K_r+K_e=K$. The recent tier $\mathcal{R}_t$ is a FIFO queue that stores the freshest observations, while the exemplar tier $\mathcal{E}_t$ stores older observations selected by the policy.

New observations first enter the recent queue $\mathcal{R}_t$. When $\mathcal{R}_t$ exceeds its capacity $K_r$, the oldest point in the queue is removed from $\mathcal{R}_t$ and becomes a candidate $c_t$. The policy then chooses whether to discard this candidate, leaving the exemplar bank unchanged, or to insert it into $\mathcal{E}_t$. If $\mathcal{E}_t$ is already full, inserting $c_t$ requires evicting one exemplar slot. We refer to these two operations as \textsc{keep} and \textsc{insert}: \textsc{keep} keeps the current memory state and discards the candidate, while \textsc{insert} promotes the candidate into the exemplar bank.

Each stored point carries two annotations in addition to its input-output values: a learned source token indicating whether the point belongs to $\mathcal{R}_t$ or $\mathcal{E}_t$, and a learned embedding of $\log(1+\mathrm{age})$, where age is the number of stream steps since the point was observed. These annotations are used by the encoder and policy; the underlying NP context remains the set of stored input-output pairs in $\mathcal{M}_t$.

\subsection{Gated two-branch encoder}
\label{sec:method:gate}

Each tier is encoded by its own backbone branch and the two outputs are fused per query. For R-ANP the two branches are independent self-attention $\to$ cross-attention stacks on top of the ANP backbone of \citet{kim2019attentive}; for R-ConvCNP they are independent 1-D convolutional stacks on top of the SetConv operator of \citet{gordon2019convolutional}. The two branches share architecture but not weights, so the encoder can specialize its treatment of recent versus exemplar context.

The branch outputs have the same form as the query-level representation $z_*$, but are computed separately on the recent and exemplar tiers. Let $z_r$ and $z_e$ be these per-query representations from the recent and exemplar branches at query $x_*$, and let $q$ be the backbone's encoding of $x_*$. A learned per feature sigmoid gate fuses them:
\begin{align}
    g &= \mathrm{sigm}\!\big(\mathrm{MLP}_g([\,q\,;\,z_r\,;\,z_e\,])\big),
    \nonumber \\
    z &= g \odot z_r + (\mathbf{1} - g)\odot z_e,
    \label{eq:gate}
\end{align}
where $\odot$ is element-wise product and $g \in [0,1]^{d}$ is applied per feature. The fused $z$ is concatenated with $x_*$ and decoded as in the underlying NP backbone.

\subsection{Insertion/eviction policy}

\paragraph{State.}
At each decision, the policy decides whether the candidate should enter the exemplar bank and, if so, which stored exemplar to replace. Its state summarizes the candidate, the current memory, and their predictive relationship under the backbone. Writing the current candidate as $c_t=(x_t^c,y_t^c)$, where $c_t$ is the point leaving the recent FIFO queue, and using the backbone point encoder $e_\phi$ from Eq.~\ref{eq:point-encoder}, the policy conditions on the candidate embedding $h_c=e_\phi(c_t)$ and a mean-pooled embedding $h_m$ of the current memory.

The global feature for the \textsc{keep}/\textsc{insert} head is
\begin{equation}
s_t^{\mathrm{global}}
=
\big[
h_c;
h_m
\big],
\label{eq:policy-global-state}
\end{equation}
Each exemplar slot $j$ is scored with a slot-specific feature
\begin{equation}
s_{t,j}^{\mathrm{slot}}
=
\big[
s_t^{\mathrm{global}};
h_j;
\log(1+\mathrm{age}_j)
\big],
\label{eq:policy-slot-state}
\end{equation}
where $h_j=e_\phi(m_j)$ is the embedding of exemplar slot $j$.

\paragraph{Action and policy network.}
At each decision, the policy chooses whether to discard the candidate or insert it into the exemplar bank. We write the action as $a_t=(o_t,j_t)$, where $o_t\in\{\textsc{keep},\textsc{insert}\}$ and $j_t$ is an eviction slot used only when insertion requires replacing a full exemplar bank. The policy factorizes into an operation head and, when needed, a slot head. The operation head reads the global feature $s_t^{\mathrm{global}}$ from Eq.~\ref{eq:policy-global-state} and outputs $\pi_\theta(o_t\mid s_t)$.

For eviction, the slot head applies the same MLP to each slot feature $s_{t,j}^{\mathrm{slot}}$ from Eq.~\ref{eq:policy-slot-state}, producing logits $\ell_{t,j}$ and a distribution over slots,
\begin{equation}
    \pi_\theta(j_t=j\mid s_t,o_t=\textsc{insert})
    =
    \frac{\exp(\ell_{t,j})}
    {\sum_{k=1}^{|\mathcal{E}_t|}\exp(\ell_{t,k})}.
    \label{eq:slot-policy}
\end{equation}
Sharing the slot MLP across exemplar slots makes the eviction distribution permutation-equivariant. When no eviction is required, the slot head is masked out and the action probability reduces to the operation probability. Full architecture and hyperparameter settings for the policy and value networks are given in \extref{Appendix~\ref{app:backbones}}.

\begin{figure}[t]
\centering
\includegraphics[width=\columnwidth]{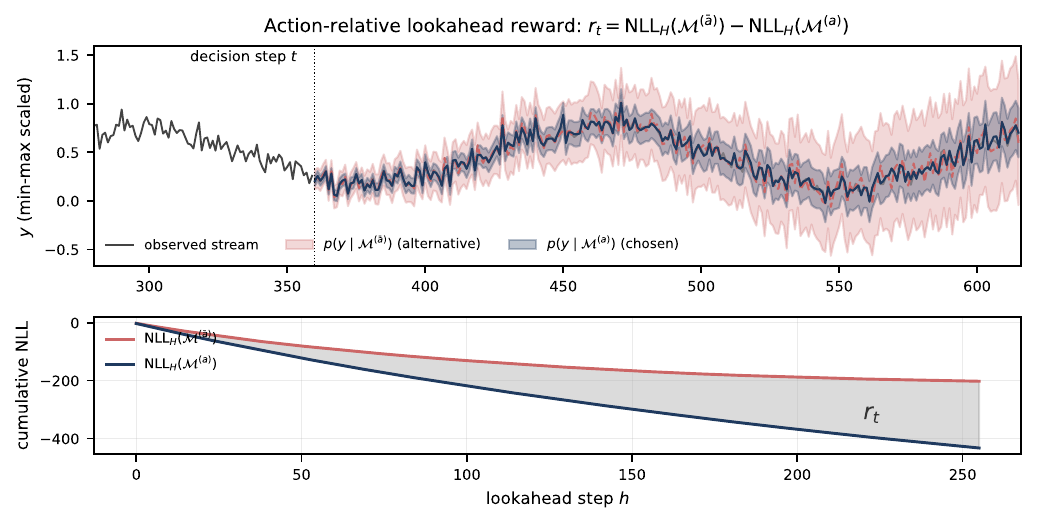}
\caption{\textbf{Action-relative lookahead reward.} \emph{Top:} predictive bands (mean $\pm$ std) under the chosen memory (blue) and the counterfactual $\bar a$ (red) after decision step $t$. \emph{Bottom:} cumulative NLL of each; $r_t$ is their difference at the chosen offsets.}
\label{fig:reward-concept}
\end{figure}

\paragraph{Reward.}
For an action $a$ that yields memory $\mathcal{M}_t^{(a)}$ and a finite set of positive lookahead \emph{offsets} $\Delta \subset \mathbb{N}_{>0}$, define the lookahead negative log-likelihood
\begin{equation}
\mathrm{NLL}_\Delta\!\big(\mathcal{M}_t^{(a)}\big) \;=\;
- \sum_{\delta \in \Delta} \log p_\phi\!\big(y_{t+\delta} \,\big|\, x_{t+\delta};\, \mathcal{M}_t^{(a)}\big),
\label{eq:lookahead-nll}
\end{equation}
evaluated against the same backbone $f_\phi$ and the same observed future $\{(x_{t+\delta}, y_{t+\delta})\}_{\delta \in \Delta}$. The reward is the \emph{action-relative} lookahead gain
\begin{equation}
r_t \;=\; \mathrm{NLL}_\Delta\!\big(\mathcal{M}_t^{(\bar a)}\big)
       \;-\; \mathrm{NLL}_\Delta\!\big(\mathcal{M}_t^{(a)}\big),
\label{eq:reward}
\end{equation}
where $\bar a$ is the counterfactual: \textsc{keep} if \textsc{insert} was executed, otherwise \textsc{insert} at the greedy slot $\arg\max_j \ell_{t,j}$ (Eq.~\ref{eq:slot-policy}), evaluated on a buffer copy (Figure~\ref{fig:reward-concept}). Offsets are clipped to the training prefix (first 80\% of each stream), so no held-out observation enters training. Multiple offsets capture both short- and long-range payoffs, whose time scale varies across streams. Scoring both memories with the same backbone on the same future reduces the variance from backbone quality and stream noise, though it does not establish causal credit. The implemented reward also adds shaping terms, given in \extref{Appendix~\ref{app:training}}.

\section{Experiments}
\label{sec:experiments}

We evaluate RNP across four streaming benchmarks at memory budgets $K \in \{16, 32, 64, 128\}$, with $K_r = K_e = K/2$. The benchmarks span qualitatively different memory regimes: time-delayed streams reward retaining structurally specific past observations; abrupt streams reward forgetting old regimes quickly; Abrupt-MNIST is a 2-D pixel stream with abrupt switches between digit families; WEEE is a real wearable stream that rewards retaining longer-term physiological biomarkers from earlier activity stages in memory. Tables~\ref{tab:results-td} and \ref{tab:results-other} report tail-20\% NLL for every (model, stream, $K$). Here, tail-20\% NLL means the mean negative log-likelihood evaluated over the final 20\% of each stream; each tail point is scored before it enters memory, and no parameters are updated on the tail. 

\paragraph{Models.}
We compare nine models throughout. Five are vanilla NP-family baselines: NP \citep{garnelo2018neural}, CNP \citep{garnelo2018conditional}, ANP \citep{kim2019attentive}, ConvCNP \citep{gordon2019convolutional}, and the latent ConvCNP variant MCLNP \citep{wang2022uncertainty}. Two are heuristic memory baselines pairing the ANP backbone with a fixed selector at the same context budget $K$. At step $t$ with the bank full: \textsc{ANP-Reservoir} \citep{vitter1985random} runs Vitter's reservoir sampling, inserting with probability $K/t$ and evicting a uniformly random slot,
\begin{equation}
\Pr(\textsc{insert}) = K/t, \quad j^* \sim \mathrm{Uniform}(\{1,\dots,K\});
\label{eq:reservoir}
\end{equation}
\textsc{ANP-Surprise} greedily retains the top-$K$ points by surprise, where the surprise of a candidate $c_t=(x_t^c,y_t^c)$ is its negative log-likelihood under the current memory,
\begin{equation}
\mathrm{surp}_t = -\log p_\phi\!\big(y_t^c \mid x_t^c;\mathcal{M}_t\big).
\label{eq:surprise}
\end{equation}
The heuristic inserts when $\mathrm{surp}_t$ exceeds the smallest stored surprise and evicts that slot,
\begin{equation}
\textsc{insert} \text{ if } \mathrm{surp}_t > \min_j s_j, \quad
j^* = \arg\min_j s_j,
\label{eq:surprise-heuristic}
\end{equation}
where $s_j$ is the stored surprise of slot $j$. The remaining two models are our \textbf{R-ANP} and \textbf{R-ConvCNP}. All methods share the same context budget $K$ and backbone update budget. Each experiment uses seeds $0$ through $9$. We report seed-mean NLL $\pm$ std; lower is better.

\begin{table*}[t]
\centering
\scriptsize
\setlength{\tabcolsep}{3.0pt}
\caption{\textbf{NLL (mean $\pm$ std) on the time-delayed streams across the memory-budget sweep.} Lower is better. Bold marks the winner across all nine models.}
\label{tab:results-td}
\begin{tabular}{lcccccccc}
\toprule
 & \multicolumn{8}{c}{Time-Delayed} \\
\cmidrule(lr){2-9}
 & \multicolumn{4}{c}{Mackey-Glass} & \multicolumn{4}{c}{Hill} \\
\cmidrule(lr){2-5}\cmidrule(lr){6-9}
Model & 16 & 32 & 64 & 128 & 16 & 32 & 64 & 128 \\
\midrule
NP & $-0.86{\scriptscriptstyle\,\pm\,}0.07$ & $-0.38{\scriptscriptstyle\,\pm\,}0.16$ & $0.00{\scriptscriptstyle\,\pm\,}0.08$ & $0.05{\scriptscriptstyle\,\pm\,}0.07$ & $-0.96{\scriptscriptstyle\,\pm\,}0.14$ & $-0.35{\scriptscriptstyle\,\pm\,}0.14$ & $0.06{\scriptscriptstyle\,\pm\,}0.06$ & $0.30{\scriptscriptstyle\,\pm\,}0.04$ \\
CNP & $-0.89{\scriptscriptstyle\,\pm\,}0.06$ & $-0.44{\scriptscriptstyle\,\pm\,}0.08$ & $-0.01{\scriptscriptstyle\,\pm\,}0.05$ & $-0.06{\scriptscriptstyle\,\pm\,}0.08$ & $-0.92{\scriptscriptstyle\,\pm\,}0.14$ & $-0.42{\scriptscriptstyle\,\pm\,}0.10$ & $0.06{\scriptscriptstyle\,\pm\,}0.11$ & $0.33{\scriptscriptstyle\,\pm\,}0.08$ \\
ANP & $-1.24{\scriptscriptstyle\,\pm\,}0.09$ & $-0.99{\scriptscriptstyle\,\pm\,}0.06$ & $-0.71{\scriptscriptstyle\,\pm\,}0.14$ & $\mathbf{-1.46}{\scriptscriptstyle\,\pm\,}0.21$ & $-1.57{\scriptscriptstyle\,\pm\,}0.14$ & $-1.14{\scriptscriptstyle\,\pm\,}0.06$ & $-0.66{\scriptscriptstyle\,\pm\,}0.04$ & $\mathbf{-1.67}{\scriptscriptstyle\,\pm\,}0.21$ \\
ConvCNP & $-1.05{\scriptscriptstyle\,\pm\,}0.08$ & $-0.57{\scriptscriptstyle\,\pm\,}0.08$ & $-0.09{\scriptscriptstyle\,\pm\,}0.05$ & $-0.24{\scriptscriptstyle\,\pm\,}0.04$ & $-1.25{\scriptscriptstyle\,\pm\,}0.09$ & $-0.73{\scriptscriptstyle\,\pm\,}0.08$ & $-0.17{\scriptscriptstyle\,\pm\,}0.04$ & $0.26{\scriptscriptstyle\,\pm\,}0.04$ \\
MCLNP & $0.24{\scriptscriptstyle\,\pm\,}0.31$ & $0.14{\scriptscriptstyle\,\pm\,}0.18$ & $0.04{\scriptscriptstyle\,\pm\,}0.08$ & $0.36{\scriptscriptstyle\,\pm\,}0.17$ & $0.88{\scriptscriptstyle\,\pm\,}0.21$ & $0.83{\scriptscriptstyle\,\pm\,}0.28$ & $1.30{\scriptscriptstyle\,\pm\,}0.42$ & $0.92{\scriptscriptstyle\,\pm\,}0.24$ \\
ANP-Reservoir & $0.71{\scriptscriptstyle\,\pm\,}0.06$ & $0.24{\scriptscriptstyle\,\pm\,}0.06$ & $-0.34{\scriptscriptstyle\,\pm\,}0.07$ & $0.92{\scriptscriptstyle\,\pm\,}0.13$ & $1.11{\scriptscriptstyle\,\pm\,}0.08$ & $0.75{\scriptscriptstyle\,\pm\,}0.06$ & $-0.07{\scriptscriptstyle\,\pm\,}0.10$ & $-0.85{\scriptscriptstyle\,\pm\,}0.09$ \\
ANP-Surprise & $0.01{\scriptscriptstyle\,\pm\,}0.12$ & $-0.41{\scriptscriptstyle\,\pm\,}0.05$ & $-0.78{\scriptscriptstyle\,\pm\,}0.09$ & $1.78{\scriptscriptstyle\,\pm\,}0.08$ & $0.90{\scriptscriptstyle\,\pm\,}0.07$ & $0.48{\scriptscriptstyle\,\pm\,}0.09$ & $-0.29{\scriptscriptstyle\,\pm\,}0.13$ & $-1.25{\scriptscriptstyle\,\pm\,}0.21$ \\
\midrule
R-ANP & $\mathbf{-1.32}{\scriptscriptstyle\,\pm\,}0.10$ & $\mathbf{-1.31}{\scriptscriptstyle\,\pm\,}0.13$ & $\mathbf{-0.92}{\scriptscriptstyle\,\pm\,}0.12$ & $-1.04{\scriptscriptstyle\,\pm\,}0.19$ & $\mathbf{-1.58}{\scriptscriptstyle\,\pm\,}0.17$ & $\mathbf{-1.77}{\scriptscriptstyle\,\pm\,}0.20$ & $\mathbf{-1.51}{\scriptscriptstyle\,\pm\,}0.17$ & $0.15{\scriptscriptstyle\,\pm\,}0.17$ \\
R-ConvCNP & $-0.90{\scriptscriptstyle\,\pm\,}0.11$ & $-0.70{\scriptscriptstyle\,\pm\,}0.15$ & $-0.33{\scriptscriptstyle\,\pm\,}0.09$ & $-0.02{\scriptscriptstyle\,\pm\,}0.05$ & $-1.13{\scriptscriptstyle\,\pm\,}0.58$ & $-0.84{\scriptscriptstyle\,\pm\,}0.41$ & $-0.58{\scriptscriptstyle\,\pm\,}0.19$ & $-0.16{\scriptscriptstyle\,\pm\,}0.14$ \\
\bottomrule
\end{tabular}

\vspace{0.6em}

\begin{tabular}{lcccccccc}
\toprule
 & \multicolumn{8}{c}{Time-Delayed} \\
\cmidrule(lr){2-9}
 & \multicolumn{4}{c}{Nicholson} & \multicolumn{4}{c}{Ikeda} \\
\cmidrule(lr){2-5}\cmidrule(lr){6-9}
Model & 16 & 32 & 64 & 128 & 16 & 32 & 64 & 128 \\
\midrule
NP & $-0.53{\scriptscriptstyle\,\pm\,}0.20$ & $0.01{\scriptscriptstyle\,\pm\,}0.14$ & $0.53{\scriptscriptstyle\,\pm\,}0.04$ & $0.34{\scriptscriptstyle\,\pm\,}0.04$ & $-1.88{\scriptscriptstyle\,\pm\,}0.16$ & $-1.82{\scriptscriptstyle\,\pm\,}0.15$ & $-1.87{\scriptscriptstyle\,\pm\,}0.15$ & $-1.83{\scriptscriptstyle\,\pm\,}0.30$ \\
CNP & $-0.44{\scriptscriptstyle\,\pm\,}0.06$ & $0.11{\scriptscriptstyle\,\pm\,}0.03$ & $0.50{\scriptscriptstyle\,\pm\,}0.04$ & $0.32{\scriptscriptstyle\,\pm\,}0.02$ & $-1.95{\scriptscriptstyle\,\pm\,}0.13$ & $-1.95{\scriptscriptstyle\,\pm\,}0.18$ & $-1.95{\scriptscriptstyle\,\pm\,}0.12$ & $-1.95{\scriptscriptstyle\,\pm\,}0.13$ \\
ANP & $-1.07{\scriptscriptstyle\,\pm\,}0.12$ & $-0.71{\scriptscriptstyle\,\pm\,}0.03$ & $\mathbf{-1.16}{\scriptscriptstyle\,\pm\,}0.18$ & $\mathbf{-1.45}{\scriptscriptstyle\,\pm\,}0.32$ & $-1.89{\scriptscriptstyle\,\pm\,}0.22$ & $-1.92{\scriptscriptstyle\,\pm\,}0.13$ & $-1.91{\scriptscriptstyle\,\pm\,}0.18$ & $-1.95{\scriptscriptstyle\,\pm\,}0.13$ \\
ConvCNP & $-0.86{\scriptscriptstyle\,\pm\,}0.06$ & $-0.23{\scriptscriptstyle\,\pm\,}0.05$ & $0.38{\scriptscriptstyle\,\pm\,}0.03$ & $0.28{\scriptscriptstyle\,\pm\,}0.05$ & $\mathbf{-1.97}{\scriptscriptstyle\,\pm\,}0.12$ & $-1.94{\scriptscriptstyle\,\pm\,}0.14$ & $-1.95{\scriptscriptstyle\,\pm\,}0.17$ & $-1.92{\scriptscriptstyle\,\pm\,}0.18$ \\
MCLNP & $0.29{\scriptscriptstyle\,\pm\,}0.14$ & $0.42{\scriptscriptstyle\,\pm\,}0.12$ & $0.57{\scriptscriptstyle\,\pm\,}0.06$ & $1.74{\scriptscriptstyle\,\pm\,}0.54$ & $-0.57{\scriptscriptstyle\,\pm\,}0.01$ & $-0.57{\scriptscriptstyle\,\pm\,}0.01$ & $-0.57{\scriptscriptstyle\,\pm\,}0.01$ & $-0.57{\scriptscriptstyle\,\pm\,}0.01$ \\
ANP-Reservoir & $1.43{\scriptscriptstyle\,\pm\,}0.05$ & $0.79{\scriptscriptstyle\,\pm\,}0.08$ & $-0.13{\scriptscriptstyle\,\pm\,}0.06$ & $1.38{\scriptscriptstyle\,\pm\,}0.26$ & $-1.91{\scriptscriptstyle\,\pm\,}0.19$ & $-1.93{\scriptscriptstyle\,\pm\,}0.12$ & $-1.92{\scriptscriptstyle\,\pm\,}0.18$ & $-1.95{\scriptscriptstyle\,\pm\,}0.12$ \\
ANP-Surprise & $1.21{\scriptscriptstyle\,\pm\,}0.13$ & $0.33{\scriptscriptstyle\,\pm\,}0.12$ & $-0.90{\scriptscriptstyle\,\pm\,}0.12$ & $0.85{\scriptscriptstyle\,\pm\,}0.16$ & $-1.95{\scriptscriptstyle\,\pm\,}0.13$ & $-1.94{\scriptscriptstyle\,\pm\,}0.11$ & $-1.93{\scriptscriptstyle\,\pm\,}0.14$ & $-1.95{\scriptscriptstyle\,\pm\,}0.12$ \\
\midrule
R-ANP & $\mathbf{-1.28}{\scriptscriptstyle\,\pm\,}0.59$ & $\mathbf{-1.55}{\scriptscriptstyle\,\pm\,}0.21$ & $-1.08{\scriptscriptstyle\,\pm\,}0.16$ & $-1.09{\scriptscriptstyle\,\pm\,}0.22$ & $-1.95{\scriptscriptstyle\,\pm\,}0.11$ & $\mathbf{-1.96}{\scriptscriptstyle\,\pm\,}0.12$ & $\mathbf{-1.96}{\scriptscriptstyle\,\pm\,}0.12$ & $\mathbf{-1.96}{\scriptscriptstyle\,\pm\,}0.12$ \\
R-ConvCNP & $-0.65{\scriptscriptstyle\,\pm\,}0.40$ & $-0.46{\scriptscriptstyle\,\pm\,}0.35$ & $-0.16{\scriptscriptstyle\,\pm\,}0.17$ & $0.31{\scriptscriptstyle\,\pm\,}0.19$ & $-1.62{\scriptscriptstyle\,\pm\,}0.33$ & $-1.74{\scriptscriptstyle\,\pm\,}0.24$ & $-1.83{\scriptscriptstyle\,\pm\,}0.18$ & $-1.84{\scriptscriptstyle\,\pm\,}0.17$ \\
\bottomrule
\end{tabular}

\end{table*}

\begin{table*}[t]
\centering
\scriptsize
\setlength{\tabcolsep}{3.0pt}
\caption{\textbf{NLL (mean $\pm$ std) on the regime-switching, Abrupt-MNIST, and WEEE benchmarks across the memory-budget sweep.} Lower is better. Bold marks the winner across all nine models.}
\label{tab:results-other}
\begin{tabular}{lcccccccc}
\toprule
 & \multicolumn{8}{c}{Abrupt} \\
\cmidrule(lr){2-9}
 & \multicolumn{4}{c}{GP} & \multicolumn{4}{c}{DDE} \\
\cmidrule(lr){2-5}\cmidrule(lr){6-9}
Model & 16 & 32 & 64 & 128 & 16 & 32 & 64 & 128 \\
\midrule
NP & $-1.83{\scriptscriptstyle\,\pm\,}0.06$ & $-1.49{\scriptscriptstyle\,\pm\,}0.22$ & $-1.10{\scriptscriptstyle\,\pm\,}0.14$ & $-0.82{\scriptscriptstyle\,\pm\,}0.19$ & $0.29{\scriptscriptstyle\,\pm\,}0.02$ & $0.29{\scriptscriptstyle\,\pm\,}0.01$ & $0.29{\scriptscriptstyle\,\pm\,}0.02$ & $0.30{\scriptscriptstyle\,\pm\,}0.03$ \\
CNP & $-1.84{\scriptscriptstyle\,\pm\,}0.15$ & $-1.53{\scriptscriptstyle\,\pm\,}0.16$ & $-1.17{\scriptscriptstyle\,\pm\,}0.24$ & $-0.83{\scriptscriptstyle\,\pm\,}0.22$ & $0.30{\scriptscriptstyle\,\pm\,}0.05$ & $0.31{\scriptscriptstyle\,\pm\,}0.04$ & $0.31{\scriptscriptstyle\,\pm\,}0.04$ & $0.33{\scriptscriptstyle\,\pm\,}0.04$ \\
ANP & $-1.86{\scriptscriptstyle\,\pm\,}0.08$ & $-1.55{\scriptscriptstyle\,\pm\,}0.13$ & $-1.14{\scriptscriptstyle\,\pm\,}0.14$ & $-0.85{\scriptscriptstyle\,\pm\,}0.16$ & $-0.05{\scriptscriptstyle\,\pm\,}0.04$ & $0.26{\scriptscriptstyle\,\pm\,}0.01$ & $0.27{\scriptscriptstyle\,\pm\,}0.03$ & $0.26{\scriptscriptstyle\,\pm\,}0.01$ \\
ConvCNP & $-1.54{\scriptscriptstyle\,\pm\,}0.45$ & $-1.22{\scriptscriptstyle\,\pm\,}0.34$ & $-1.05{\scriptscriptstyle\,\pm\,}0.19$ & $-0.70{\scriptscriptstyle\,\pm\,}0.18$ & $0.24{\scriptscriptstyle\,\pm\,}0.02$ & $0.25{\scriptscriptstyle\,\pm\,}0.01$ & $0.26{\scriptscriptstyle\,\pm\,}0.03$ & $0.26{\scriptscriptstyle\,\pm\,}0.01$ \\
MCLNP & $0.05{\scriptscriptstyle\,\pm\,}0.61$ & $0.03{\scriptscriptstyle\,\pm\,}0.46$ & $-0.03{\scriptscriptstyle\,\pm\,}0.24$ & $-0.00{\scriptscriptstyle\,\pm\,}0.33$ & $0.27{\scriptscriptstyle\,\pm\,}0.02$ & $0.27{\scriptscriptstyle\,\pm\,}0.03$ & $0.27{\scriptscriptstyle\,\pm\,}0.02$ & $0.29{\scriptscriptstyle\,\pm\,}0.02$ \\
ANP-Reservoir & $0.08{\scriptscriptstyle\,\pm\,}0.45$ & $0.19{\scriptscriptstyle\,\pm\,}0.52$ & $-0.09{\scriptscriptstyle\,\pm\,}0.36$ & $-0.30{\scriptscriptstyle\,\pm\,}0.31$ & $0.41{\scriptscriptstyle\,\pm\,}0.05$ & $0.26{\scriptscriptstyle\,\pm\,}0.01$ & $0.26{\scriptscriptstyle\,\pm\,}0.02$ & $0.26{\scriptscriptstyle\,\pm\,}0.01$ \\
ANP-Surprise & $-0.58{\scriptscriptstyle\,\pm\,}0.52$ & $-0.43{\scriptscriptstyle\,\pm\,}0.53$ & $-0.43{\scriptscriptstyle\,\pm\,}0.43$ & $-0.44{\scriptscriptstyle\,\pm\,}0.38$ & $0.41{\scriptscriptstyle\,\pm\,}0.06$ & $0.26{\scriptscriptstyle\,\pm\,}0.01$ & $0.26{\scriptscriptstyle\,\pm\,}0.01$ & $0.26{\scriptscriptstyle\,\pm\,}0.01$ \\
\midrule
R-ANP & $\mathbf{-1.90}{\scriptscriptstyle\,\pm\,}0.08$ & $\mathbf{-1.89}{\scriptscriptstyle\,\pm\,}0.08$ & $\mathbf{-1.82}{\scriptscriptstyle\,\pm\,}0.10$ & $\mathbf{-1.75}{\scriptscriptstyle\,\pm\,}0.07$ & $\mathbf{-0.23}{\scriptscriptstyle\,\pm\,}0.07$ & $\mathbf{-0.24}{\scriptscriptstyle\,\pm\,}0.07$ & $\mathbf{-0.14}{\scriptscriptstyle\,\pm\,}0.19$ & $\mathbf{0.04}{\scriptscriptstyle\,\pm\,}0.24$ \\
R-ConvCNP & $-0.39{\scriptscriptstyle\,\pm\,}0.27$ & $-0.39{\scriptscriptstyle\,\pm\,}0.25$ & $-0.39{\scriptscriptstyle\,\pm\,}0.26$ & $-0.39{\scriptscriptstyle\,\pm\,}0.24$ & $0.24{\scriptscriptstyle\,\pm\,}0.01$ & $0.26{\scriptscriptstyle\,\pm\,}0.01$ & $0.27{\scriptscriptstyle\,\pm\,}0.02$ & $0.28{\scriptscriptstyle\,\pm\,}0.05$ \\
\bottomrule
\end{tabular}

\vspace{0.6em}

\begin{tabular}{lcccccccc}
\toprule
 & \multicolumn{4}{c}{MNIST} & \multicolumn{4}{c}{WEEE} \\
\cmidrule(lr){2-5}\cmidrule(lr){6-9}
 & \multicolumn{4}{c}{} & \multicolumn{4}{c}{} \\
Model & 16 & 32 & 64 & 128 & 16 & 32 & 64 & 128 \\
\midrule
NP & $0.06{\scriptscriptstyle\,\pm\,}0.04$ & $0.06{\scriptscriptstyle\,\pm\,}0.04$ & $0.06{\scriptscriptstyle\,\pm\,}0.04$ & $0.06{\scriptscriptstyle\,\pm\,}0.04$ & $3.34{\scriptscriptstyle\,\pm\,}0.08$ & $3.40{\scriptscriptstyle\,\pm\,}0.08$ & $3.45{\scriptscriptstyle\,\pm\,}0.08$ & $3.48{\scriptscriptstyle\,\pm\,}0.08$ \\
CNP & $0.03{\scriptscriptstyle\,\pm\,}0.07$ & $0.04{\scriptscriptstyle\,\pm\,}0.07$ & $0.04{\scriptscriptstyle\,\pm\,}0.07$ & $0.04{\scriptscriptstyle\,\pm\,}0.07$ & $3.37{\scriptscriptstyle\,\pm\,}0.04$ & $3.40{\scriptscriptstyle\,\pm\,}0.04$ & $3.43{\scriptscriptstyle\,\pm\,}0.03$ & $3.40{\scriptscriptstyle\,\pm\,}0.04$ \\
ANP & $0.10{\scriptscriptstyle\,\pm\,}0.08$ & $0.10{\scriptscriptstyle\,\pm\,}0.08$ & $0.10{\scriptscriptstyle\,\pm\,}0.08$ & $0.10{\scriptscriptstyle\,\pm\,}0.08$ & $3.37{\scriptscriptstyle\,\pm\,}0.02$ & $3.40{\scriptscriptstyle\,\pm\,}0.01$ & $3.44{\scriptscriptstyle\,\pm\,}0.01$ & $3.45{\scriptscriptstyle\,\pm\,}0.02$ \\
ConvCNP & $0.14{\scriptscriptstyle\,\pm\,}0.07$ & $0.14{\scriptscriptstyle\,\pm\,}0.07$ & $0.14{\scriptscriptstyle\,\pm\,}0.07$ & $0.14{\scriptscriptstyle\,\pm\,}0.07$ & $3.34{\scriptscriptstyle\,\pm\,}0.04$ & $3.38{\scriptscriptstyle\,\pm\,}0.04$ & $3.42{\scriptscriptstyle\,\pm\,}0.05$ & $3.37{\scriptscriptstyle\,\pm\,}0.07$ \\
MCLNP & $0.01{\scriptscriptstyle\,\pm\,}0.17$ & $0.01{\scriptscriptstyle\,\pm\,}0.17$ & $0.01{\scriptscriptstyle\,\pm\,}0.17$ & $0.01{\scriptscriptstyle\,\pm\,}0.17$ & $4.22{\scriptscriptstyle\,\pm\,}0.00$ & $4.22{\scriptscriptstyle\,\pm\,}0.00$ & $4.29{\scriptscriptstyle\,\pm\,}0.00$ & $4.30{\scriptscriptstyle\,\pm\,}0.00$ \\
ANP-Reservoir & $0.09{\scriptscriptstyle\,\pm\,}0.08$ & $0.09{\scriptscriptstyle\,\pm\,}0.08$ & $0.09{\scriptscriptstyle\,\pm\,}0.08$ & $0.09{\scriptscriptstyle\,\pm\,}0.08$ & $1.66{\scriptscriptstyle\,\pm\,}0.02$ & $1.66{\scriptscriptstyle\,\pm\,}0.01$ & $1.69{\scriptscriptstyle\,\pm\,}0.01$ & $1.70{\scriptscriptstyle\,\pm\,}0.01$ \\
ANP-Surprise & $0.18{\scriptscriptstyle\,\pm\,}0.05$ & $0.15{\scriptscriptstyle\,\pm\,}0.09$ & $0.15{\scriptscriptstyle\,\pm\,}0.08$ & $0.15{\scriptscriptstyle\,\pm\,}0.08$ & $1.62{\scriptscriptstyle\,\pm\,}0.02$ & $1.62{\scriptscriptstyle\,\pm\,}0.01$ & $1.62{\scriptscriptstyle\,\pm\,}0.02$ & $1.62{\scriptscriptstyle\,\pm\,}0.01$ \\
\midrule
R-ANP & $0.03{\scriptscriptstyle\,\pm\,}0.04$ & $0.01{\scriptscriptstyle\,\pm\,}0.05$ & $0.01{\scriptscriptstyle\,\pm\,}0.05$ & $0.00{\scriptscriptstyle\,\pm\,}0.05$ & $\mathbf{1.55}{\scriptscriptstyle\,\pm\,}0.02$ & $\mathbf{1.55}{\scriptscriptstyle\,\pm\,}0.01$ & $\mathbf{1.56}{\scriptscriptstyle\,\pm\,}0.04$ & $\mathbf{1.56}{\scriptscriptstyle\,\pm\,}0.02$ \\
R-ConvCNP & $\mathbf{-0.21}{\scriptscriptstyle\,\pm\,}0.10$ & $\mathbf{-0.25}{\scriptscriptstyle\,\pm\,}0.12$ & $\mathbf{-0.24}{\scriptscriptstyle\,\pm\,}0.12$ & $\mathbf{-0.17}{\scriptscriptstyle\,\pm\,}0.23$ & $1.56{\scriptscriptstyle\,\pm\,}0.02$ & $1.57{\scriptscriptstyle\,\pm\,}0.01$ & $1.58{\scriptscriptstyle\,\pm\,}0.02$ & $1.59{\scriptscriptstyle\,\pm\,}0.02$ \\
\bottomrule
\end{tabular}

\end{table*}

\subsection{Time-delayed functions}
\label{sec:exp-dde}

\paragraph{Streams.}
We evaluate on four canonical nonlinear delay-differential and discrete-time chaotic systems: Mackey-Glass \citep{mackey1977oscillation}, Nicholson's blowflies \citep{gurney1980nicholson}, the Hill/Goodwin negative-feedback oscillator \citep{goodwin1965oscillatory}, and the Ikeda map \citep{ikeda1979multiple}. Each stream is split into an online training prefix and a held-out evaluation tail (the final 20\% of the stream). Parameter settings, integration schemes, and observation-noise levels follow the canonical literature values. \Extref{Figure~\ref{fig:gallery} in Appendix~\ref{app:data}} shows a representative slice of each stream.

\paragraph{Results.}
R-ANP attains the lowest  NLL on most of the time-delayed streams in the sweep (Table~\ref{tab:results-td}). Notably, the heuristic memory baselines (\textsc{ANP-Reservoir}, \textsc{ANP-Surprise}) \emph{underperform} plain ANP at smaller $K$, showing that fixed selection rules can actively hurt when the right exemplars are structurally specific to the system's delay; under the same compute budget, only the learned policy improves on the unconstrained recent window. At large budgets ANP overtakes R-ANP (Mackey-Glass and Hill at $K=128$, Nicholson at $K\ge 64$): with $\mathrm{d}t=0.1$ and $\tau\le 8$, a 128-point window already spans a delay period, so curation adds little while each decision still costs two backbone passes over $K$ points; why R-ANP itself degrades needs further study. R-ANP is flat or improving with $K$ on WEEE and Abrupt-MNIST, where useful exemplars are diffuse rather than tied to one delay period.

\paragraph{What does the policy learn?}
\Extref{Figure~\ref{fig:policy-behaviour} in Appendix~\ref{app:results-figures}} shows that the two backbones converge to different curation strategies and that both adapt their keep rate across tasks. It also shows that the curated half of the buffer holds points well above the recent-window ceiling $K_r = 16$ on every task we report.

\subsection{Abrupt regime-switching streams}
\label{sec:exp-abrupt}

To test what happens when the dynamics themselves change, we run a second experiment on streams that switch regimes abruptly through the course of the stream, so the recent FIFO queue often crosses one or more regime boundaries within a single buffer turnover. \textbf{Abrupt-GP} concatenates Gaussian-process segments drawn from three kernels (RBF, Mat\'ern-$\tfrac{3}{2}$, periodic) with hyperparameters resampled per segment. \textbf{Abrupt-DDE} concatenates trajectory segments drawn from the four systems of Section~\ref{sec:exp-dde}. Both streams use the same length, train/eval split, and protocol as the time-delayed experiment, so the evaluation tail spans several regime switches. \Extref{Figure~\ref{fig:abrupt-gallery} in Appendix~\ref{app:data}} shows representative slices of both.

\paragraph{Results.}
R-ANP is the lowest-NLL model on both streams at every $K$ (Table~\ref{tab:results-other}). The gap is largest on Abrupt-DDE, where R-ANP is the only model to achieve a clearly negative tail NLL while every other model clusters near or above zero. The two settings ask different things of the policy: in Section~\ref{sec:exp-dde} the useful exemplars sit far in the past and the policy's job is to keep them; here the useful exemplars have only just arrived and the policy's job is to discard the previous regime quickly. The action-relative lookahead reward is informative about both because both show up in upcoming observations.

\subsection{Abrupt-MNIST: streaming image completion}
\label{sec:exp-mnist}

\begin{figure}[t]
\centering
\includegraphics[width=\columnwidth]{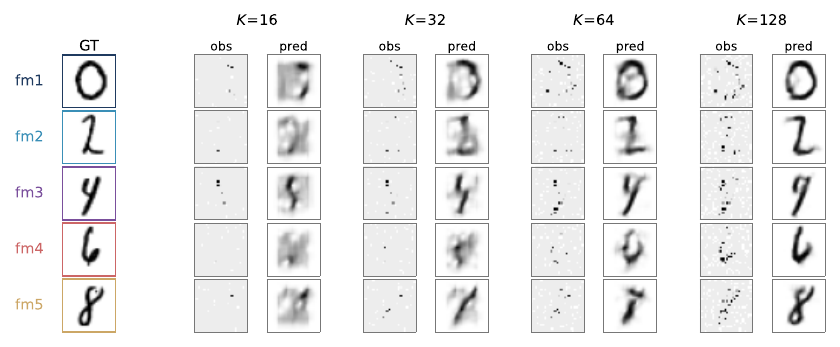}
\caption{\textbf{Abrupt-MNIST reconstructions.} One held-out image per digit family at each $K$; left tile: observed pixels, right tile: predicted mean.}
\label{fig:mnist-gallery}
\end{figure}

The third benchmark switches modality from real-valued 1-D series to 2-D image completion. \textbf{Abrupt-MNIST} emits a stream of full MNIST images. The stream alternates abruptly between five digit \emph{families} (\textsc{fm1}--\textsc{fm5}, pairing digits $\{0,1\}, \dots, \{8,9\}$) in groups of same-family images (Figure~\ref{fig:mnist-gallery}). For each image, the model observes only a masked subset of 64 pixels and must reconstruct the remaining pixels of that same $28 \times 28$ image. Memory is maintained separately from the current-image mask: each memory slot stores a compact representation of a prior image, allowing the model to transfer information across recent family shifts while keeping the reconstruction context for the current image local to that image.

\paragraph{Results.}
\textbf{R-ConvCNP} attains the lowest NLL on Abrupt-MNIST at every $K$ (Table~\ref{tab:results-other}). Where 1-D streams favor attention, image data favors the convolutional backbone: a learned memory policy on top of a translation-equivariant SetConv encoder extracts more signal than fixed selectors. This is the only benchmark where R-ConvCNP rather than R-ANP is the best performer, direct evidence that the recipe is backbone-agnostic.

\subsection{WEEE: wearable energy expenditure}
\label{sec:exp-weee}

The fourth benchmark moves to real, sensor-derived streams. \textbf{WEEE} comprises 17 participants wearing a Zephyr chest strap during a structured exercise protocol of seated rest, standing, two cycling stages, and two running stages. Each participant's stream pairs continuous physiological features (heart rate, breathing rate, skin temperature, posture, accelerometer-derived activity, and related signals) with their concurrent energy expenditure (kcal/min) derived from VO\textsubscript{2} and body mass. We treat each participant as an independent stream: train on that participant's recording (interleaved with the policy's online updates) and evaluate predictive NLL on the held-out 20\% tail. Numbers are mean over participants and over 10 seeds.

\paragraph{Results.}
WEEE is the hardest benchmark in absolute terms (Tables~\ref{tab:results-td}--\ref{tab:results-other}): vanilla NP-family backbones attain tail-20\% NLL in the 3.4--4.3 range versus roughly $-1$ on the 1-D streams. The first jump comes from \emph{any} memory curation: \textsc{ANP-Reservoir} and \textsc{ANP-Surprise} both drop NLL to the 1.62--1.70 range, about 1.7 nats below ANP. Unlike on the time-delayed and abrupt streams, where fixed heuristics underperform plain ANP, here the right exemplars are structurally diffuse and a fixed rule already captures most of the gain.

The second jump comes from learning the policy. R-ANP attains the lowest NLL on WEEE at every $K$. At the participant level, R-ANP beats \textsc{ANP-Surprise} on \textbf{15 of 17 participants} (one tie, one $0.001$ NLL loss) and \textsc{ANP-Reservoir} on 13 of 17 (mean NLL gain $0.107$). The median per-participant gain ($0.063$) tracks the mean ($0.064$), so the win is not outlier-driven, and the gap is preserved across the memory-budget sweep. Here the two heuristics share R-ANP's tiered buffer, annotations, and gated encoder, so only the selector differs. R-ConvCNP attains comparable NLL, suggesting the gain comes from the curation policy and not the encoder family.

\begin{table}[t]
\centering
\scriptsize
\setlength{\tabcolsep}{3pt}
\caption{\textbf{Ablations on R-ANP, time-delayed streams, $K=32$.} Tail-20\% NLL, mean $\pm$ std over 10 seeds. MG: Mackey-Glass. Bold marks the best variant per stream.}
\label{tab:ablation}
\begin{tabular}{@{}lcccc@{}}
\toprule
Variant & MG & Hill & Nicholson & Ikeda \\
\midrule
Full & $\mathbf{-1.31}{\scriptscriptstyle\,\pm\,}0.13$ & $\mathbf{-1.77}{\scriptscriptstyle\,\pm\,}0.20$ & $\mathbf{-1.55}{\scriptscriptstyle\,\pm\,}0.21$ & $\mathbf{-1.96}{\scriptscriptstyle\,\pm\,}0.12$ \\
\midrule
Rand.\ evict. & $-1.14{\scriptscriptstyle\,\pm\,}0.05$ & $-1.48{\scriptscriptstyle\,\pm\,}0.04$ & $-1.34{\scriptscriptstyle\,\pm\,}0.06$ & $-1.70{\scriptscriptstyle\,\pm\,}0.07$ \\
No joint & $-1.06{\scriptscriptstyle\,\pm\,}0.01$ & $-1.24{\scriptscriptstyle\,\pm\,}0.03$ & $-1.10{\scriptscriptstyle\,\pm\,}0.04$ & $-1.81{\scriptscriptstyle\,\pm\,}0.08$ \\
Raw reward & $-0.83{\scriptscriptstyle\,\pm\,}0.14$ & $-1.19{\scriptscriptstyle\,\pm\,}0.13$ & $-1.07{\scriptscriptstyle\,\pm\,}0.12$ & $-1.44{\scriptscriptstyle\,\pm\,}0.18$ \\
Flat memory & $-0.88{\scriptscriptstyle\,\pm\,}0.15$ & $-1.34{\scriptscriptstyle\,\pm\,}0.05$ & $-1.38{\scriptscriptstyle\,\pm\,}0.06$ & $-1.75{\scriptscriptstyle\,\pm\,}0.07$ \\
\bottomrule
\end{tabular}
\end{table}

\subsection{Memory-budget sweep}
\label{sec:exp-sweep}

We evaluate every model on every benchmark at $K \in \{16, 32, 64, 128\}$ (Tables~\ref{tab:results-td}--\ref{tab:results-other}). The best RNP variant wins in \textbf{27 of 32} settings, 25 of them significant under a paired Wilcoxon signed-rank test ($p<0.05$; \extref{Appendix~\ref{app:stats}}). R-ConvCNP retains its Abrupt-MNIST lead at every $K$ and R-ANP retains its abrupt GP, abrupt DDE, and WEEE lead at every $K$. The gain is thus present across the range of context capacities we test, with the largest absolute margins at moderate budgets where the learned curation matters most.

\subsection{Ablations}
\label{sec:exp-ablation}

We ablate four design choices of R-ANP on the time-delayed streams ($K=32$, 10 seeds). \textbf{Learned vs.\ random eviction} replaces the policy's slot head with uniformly random eviction, keeping the learned \textsc{keep}/\textsc{insert} decision unchanged. \textbf{Joint vs.\ non-joint training} freezes the backbone after pretraining and trains only the policy during the RL phase. \textbf{Counterfactual vs.\ raw reward} replaces the action-relative reward with the raw lookahead NLL of the chosen memory alone, $r_t = -\mathrm{NLL}_\Delta(\mathcal{M}_t^{(a)})$, dropping the counterfactual subtraction. \textbf{Tiered vs.\ flat memory} collapses the recent and exemplar tiers into a single undifferentiated buffer of size $K$ managed entirely by the learned policy. Table~\ref{tab:ablation} reports tail-20\% NLL for each ablation. Every ablation raises NLL on every stream: dropping the counterfactual by the most (0.48--0.58), and random eviction by 0.17--0.29. On the 1-D streams, removing the gate raises NLL by 0.70 at $K=16$, and a matched-encoder reservoir is 0.28 NLL worse than the learned selector (\extref{Appendix~\ref{app:gate}}).

\section{Conclusions and Future Work}
\label{sec:conclusion}

We posed online context curation in Neural Processes as reinforcement learning, rewarding each memory decision by the model's own lookahead log-likelihood relative to the counterfactual. RNP outperforms vanilla NP backbones and fixed memory heuristics in most settings across delay-differential, regime-switching, image, and wearable streams, on both attention and convolutional backbones.

Several directions follow. Replacing the hard counterfactual with a calibrated value function over the memory state would remove the second forward pass and amortise the counterfactual through bootstrapped returns. Richer state features may unlock further gains. Finally, an attention-based slot head over the exemplar bank would let the policy reason about pairwise relations between exemplars rather than scoring each in isolation, and other RL algorithms could replace PPO.

\bibliography{aaai2027}


\ifarxiv
\appendix
\onecolumn

\section{Neural Process Preliminaries}
\label{app:np-prelim}

This appendix expands the notation of Section~\ref{sec:method:np-prelim}. An NP with learnable parameters $\phi$ has three components: an encoder, an aggregator, and a decoder. The \emph{encoder} maps each observed input-output pair into a feature vector $h_i = e_\phi(x_i,y_i)$ as in Eq.~\ref{eq:point-encoder}, where $h_i$ is the representation of the individual context point $(x_i,y_i)$. Let
\begin{equation}
    \mathcal{H}_{\mathcal{C}}
    =
    \{h_i : (x_i,y_i)\in\mathcal{C}\}
    \label{eq:context-features}
\end{equation}
denote the set of encoded context features. The \emph{aggregator} combines these features into a query-level context representation,
\begin{equation}
    z_* = A_\phi(\mathcal{H}_{\mathcal{C}}, x_*).
    \label{eq:query-aggregate}
\end{equation}
For simple NPs, $A_\phi$ may ignore $x_*$ and reduce to a permutation-invariant pooling operation over $\mathcal{H}_{\mathcal{C}}$. For an attentive NP, $A_\phi$ applies self-attention over the context points followed by cross-attention from the query to the context. For a convolutional NP, $A_\phi$ uses SetConv and convolution to construct a representation over the input domain and evaluates it at the query.

The \emph{decoder} maps the target input and the context representation to the parameters of the predictive distribution,
\begin{equation}
    (\mu_*, \sigma_*)
    =
    d_\phi(x_*, z_*),
    \label{eq:np-decoder}
\end{equation}
which give the Gaussian predictive density of Eq.~\ref{eq:np-pred}.
 
\section{Implementation Details}
\label{app:implementation}
 
This appendix documents the model architectures, the training hyperparameters, and the per-step complexity for every experiment. Every MLP uses ReLU activations and every optimizer is Adam. The same architecture and the same hyperparameters are shared across all streams within a benchmark and across all memory budgets $K \in \{16,32,64,128\}$, where $K$ is the number of context points a model may store.

\subsection{Architecture}
\label{app:backbones}
 
We compare against five standard Neural Process (NP) baselines, summarized in Table~\ref{tab:app-baselines}. All follow the standard encoder, aggregator, and decoder structure of Neural Processes and emit a Gaussian head with diagonal covariance. All use ReLU MLPs with hidden width $r=128$ and, where a latent path is present, a latent variable of width $z=128$. They clamp the predicted log standard deviation $\log\sigma$ for stability. Reinforced Neural Processes (RNP) is built on the ANP and ConvCNP backbones. The ANP backbone is also shared by the heuristic baselines \textsc{ANP-Reservoir} and \textsc{ANP-Surprise}. MCLNP uses its ConvDeepSet encoder and coreset-style KL.

RNP adds three pieces on top of the backbone. A tiered memory holds a recent FIFO tier of size $K_r$ and a curated exemplar tier of size $K_e$, with $K_r=K_e=K/2$, and each point is tagged by a source token and a $\log(1+\mathrm{age})$ embedding. A gated two-branch encoder fuses the two tiers per query with a learned per-feature sigmoid gate, and a three-head policy reads the backbone embeddings. Table~\ref{tab:app-arch} lists the settings.

\begin{table}[!htbp]
\centering
\small
\caption{\textbf{Standard NP baselines.} Aggregator, latent path, and reference for each.}
\label{tab:app-baselines}
\begin{tabular}{llll}
\toprule
Model & Aggregation & Latent path & Reference \\
\midrule
CNP     & mean pooling             & no  & \citet{garnelo2018conditional} \\
NP      & mean pooling             & yes & \citet{garnelo2018neural} \\
ANP     & self + cross attention   & yes & \citet{kim2019attentive} \\
ConvCNP & SetConv + CNN           & no  & \citet{gordon2019convolutional} \\
MCLNP   & ConvDeepSet + coreset KL & yes & \citet{wang2022uncertainty} \\
\bottomrule
\end{tabular}
\end{table}

\begin{table}[!htbp]
\centering
\small
\caption{\textbf{Backbone and policy hyperparameters.} Held constant across experiments. Per-experiment widths and convolution settings are in Table~\ref{tab:app-per-exp}.}
\label{tab:app-arch}
\begin{tabular}{ll}
\toprule
Setting & Value \\
\midrule
\multicolumn{2}{l}{\emph{Backbones (ANP, ConvCNP)}} \\
Representation / latent width $r=z$ & 128 \\
ANP aggregation & single-head dot-product self + cross attention \\
ConvCNP aggregation & SetConv $\to$ CNN $\to$ SetConv, bandwidth init $0.5$ (learnable) \\
Predictive head & Gaussian, diagonal covariance \\
Activation / optimizer & ReLU / Adam \\
\midrule
\multicolumn{2}{l}{\emph{Policy and value network}} \\
\textsc{keep}/\textsc{insert} head & MLP $[128,128] \to 2$ logits \\
Slot (eviction) head & MLP $[128,128] \to 1$ per slot, weights shared across slots \\
Value head & MLP $[128,128] \to 1$ \\
Slot annotations & source token, $\log(1+\mathrm{age})$ embedding \\
Optimizer & Adam, learning rate $10^{-4}$ \\
\bottomrule
\end{tabular}
\end{table}

\subsection{Streams and datasets}
\label{app:data}
 
Table~\ref{tab:app-data} lists the generative and dataset settings for each stream. The delay systems use canonical parameters from their sources: Mackey-Glass \citep{mackey1977oscillation}, Hill/Goodwin \citep{goodwin1965oscillatory}, Nicholson \citep{gurney1980nicholson}, and Ikeda \citep{ikeda1979multiple}. Each stream is split into an online training prefix and the held-out final $20\%$ used for evaluation. Figures~\ref{fig:gallery} and \ref{fig:abrupt-gallery} show representative segments of the delay and regime-switching streams.

\begin{table}[!htbp]
\centering
\small
\caption{\textbf{Stream and dataset settings.} Delay systems share $\mathrm{d}t=0.1$, noise std $0.01$, and min-max scaling. Streams run $10{,}000$ steps, evaluated on the tail $20\%$ over $10$ seeds.}
\label{tab:app-data}
\begin{tabular}{ll}
\toprule
Stream & Generative / dataset settings \\
\midrule
Mackey-Glass        & $\tau=5.0$, $\beta=0.2$, $\gamma=0.1$, $n=10$ \\
Hill neg.\ feedback & $\tau=8.0$, $\alpha=0.3$, $\beta=0.1$, $k=1.0$, $n=5.0$ \\
Nicholson blowflies & $\tau=8.0$, $p=10.0$, $\delta=1.0$, $a=0.1$ \\
Ikeda               & $\tau=12.0$, $\alpha=1.0$, $\beta=2.0$ \\
\midrule
Abrupt-GP    & length-$256$ segments, kernel resampled per segment from \{Mat\'ern-$\tfrac{3}{2}$, RBF, periodic\} \\
Abrupt-DDE   & length-$256$ segments drawn from the four delay systems above \\
Abrupt-MNIST & 5 digit families ($\{0,1\},\dots,\{8,9\}$), 64 observed pixels per $28{\times}28$ image \\
WEEE         & 17 participants, Zephyr chest strap, 20 physiological channels, target energy expenditure (kcal/min) from VO\textsubscript{2} \\
\bottomrule
\end{tabular}
\end{table}

\begin{figure}[!htbp]
\centering
\includegraphics[width=0.62\textwidth]{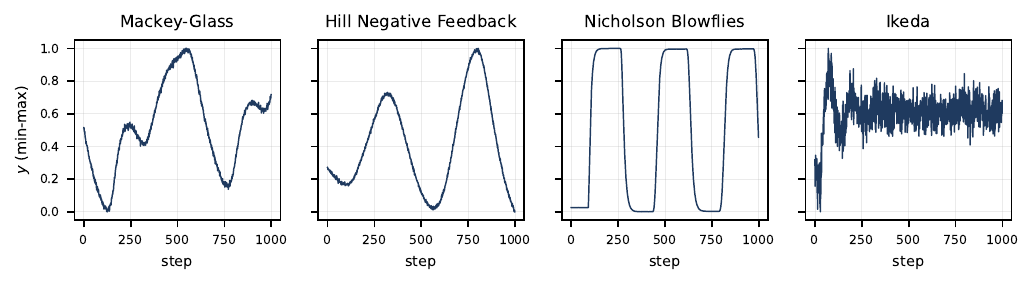}
\caption{\textbf{Time-delayed task gallery.} A representative 1000-step segment of each of the four 1-D streams used in Section~\ref{sec:exp-dde}. The four systems span quasi-periodic (Mackey-Glass), slow saturating (Hill negative feedback), sharply peaked density-dependent oscillation (Nicholson), and chaotic discrete-time (Ikeda) dynamics.}
\label{fig:gallery}
\end{figure}

\begin{figure}[!htbp]
\centering
\includegraphics[width=0.62\textwidth]{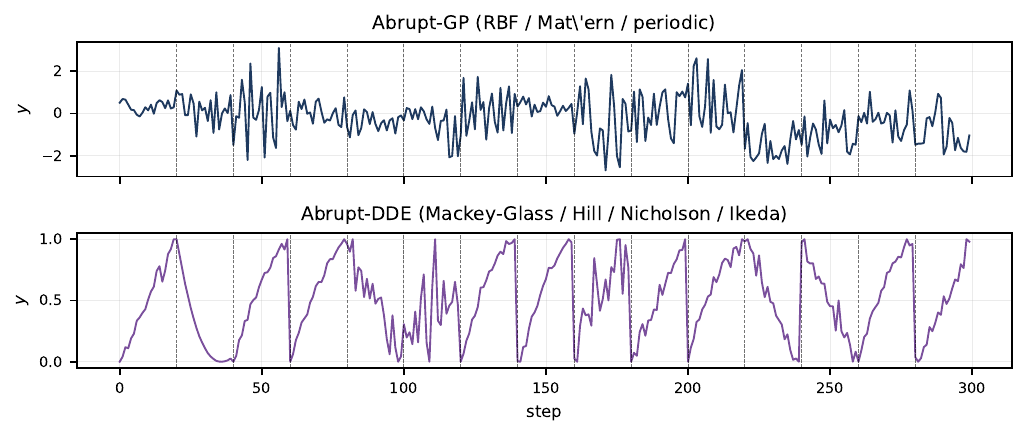}
\caption{\textbf{Abrupt-stream gallery.} Representative slices of the two regime-switching streams used in Section~\ref{sec:exp-abrupt}. Vertical dotted lines mark regime boundaries.}
\label{fig:abrupt-gallery}
\end{figure}

\subsection{Training and compute budget}
\label{app:training}
 
We train the policy with Proximal Policy Optimization (PPO)~\citep{schulman2017proximal} and Generalized Advantage Estimation (GAE)~\citep{schulman2015high} on the action-relative reward. All methods share the same total backbone update budget within a benchmark, so comparisons are made at matched compute. The vanilla NP baselines (NP, CNP, ConvCNP, MCLNP) spend the whole budget on supervised pretraining. The other methods split it into pretraining and an online joint-adaptation phase, where the backbone keeps updating alongside the policy on the stream. Table~\ref{tab:app-per-exp} gives the settings that vary by benchmark. 

We did not tune. Every setting in Tables~\ref{tab:app-arch} and \ref{tab:app-per-exp} was fixed once before the experiments and reused unchanged across all streams, benchmarks, and memory budgets. We split the buffer evenly, $K_r=K_e=K/2$, so neither tier is privileged by size, and chose $\Delta$ to span the buffer turnover time at the largest budget. No setting was selected using the held-out tail on which we report. 

\paragraph{PPO and joint training.} The critic is a value head on the trunk shared with the \textsc{keep}/\textsc{insert} head, an MLP $[128,128]\to 1$ over $s_t^{\mathrm{global}}$. Policy and critic are trained with the clipped PPO surrogate plus $0.5$ times the value loss minus a $5\times10^{-3}$ entropy bonus. GAE uses $\gamma=0.995$ and $\lambda=0.95$, with advantages normalized per batch. During joint adaptation the backbone takes at most one supervised update per PPO update, applied inside the rollout, so the reward at step $t$ uses the pre-update backbone.

\paragraph{Reward shaping.} On the 1-D streams and WEEE, the reward adds the action-relative $R^2$ gain of the predicted means. On the time-delayed and abrupt streams, each \textsc{insert} also earns a small fixed bonus net of a churn penalty. Abrupt-MNIST uses the NLL gain alone.

\paragraph{Delayed rewards.} A reward settles once its lookahead points arrive within the training prefix (the first 80\% of the stream). The lookahead window is clipped at the prefix boundary, so late decisions are scored on fewer offsets, and a decision with no valid offset is dropped from the rollout. Pending rewards are truncated, not deferred, and no evaluation label enters a gradient update of the backbone or the policy.

Each run seeds Python's \texttt{random}, NumPy, and PyTorch on CPU and GPU with the run index.

\begin{table}[!htbp]
\centering
\small
\caption{\textbf{Per-experiment settings.} ``Conv'' is channels/layers/kernel. Pretrain and Joint-adapt sum to the 5000-update backbone budget, which the NP baselines spend entirely on pretraining. Constant across benchmarks: offsets $\Delta=\{256,384,512,1024\}$, $\gamma=0.995$, $\lambda=0.95$, clip $\epsilon=0.2$, entropy $5\times10^{-3}$ (warmup $10^{-2}$), value $0.5$, $1$ epoch, learning rate $10^{-4}$.}
\label{tab:app-per-exp}
\begin{tabular}{lcccccc}
\toprule
Benchmark & Enc/Dec MLP & Conv (ch\,/\,lay\,/\,ker) & Pretrain & Joint-adapt & Rollout \\
\midrule
Time-delayed     & $[32,32]$   & $64\,/\,2\,/\,3$ & 4000 & 1000 & 1024 \\
Abrupt (GP, DDE) & $[32,32]$   & $64\,/\,2\,/\,3$ & 4000 & 1000 & 1024 \\
Abrupt-MNIST     & $[128,128]$ & $64\,/\,2\,/\,3$ & 4000 & 1000 & 1024  \\
WEEE             & $[128,128]$ & $64\,/\,2\,/\,3$ & 4000 & 1000 & 1024  \\
\bottomrule
\end{tabular}
\end{table}

\subsection{Time and space complexity}
\label{app:complexity}

RNP costs more to train than its backbone, and the same to run. Table~\ref{tab:app-complexity} gives the total training cost of each model. All experiments run on a single GPU with no distributed training. The models are small enough to train and evaluate on CPU as well.

Let $B$ be one backbone forward-and-backward pass over a memory of $K$ context points, and $N$ the number of backbone updates, so supervised training of any backbone is $\mathcal{O}(N B)$. RNP keeps this and adds the RL phase. Each of the $U$ policy updates collects a rollout of $L$ memory decisions. Every decision scores the lookahead reward under both the chosen memory and the counterfactual alternative, which takes two backbone forwards that supervised training never pays. The rollouts therefore cost $\mathcal{O}(U L B)$, and the policy updates add $\mathcal{O}(U E L\, K r^2)$ for $E$ epochs. The RL phase dominates training.

At inference the extra cost is gone. The trained policy is a single forward over the candidate and the $K_e$ exemplar slots, $\mathcal{O}(K r^2)$, which the backbone's own $\mathcal{O}\!\big((K+Q)\,r^2\big)$ prediction absorbs, where $Q$ is the number of query points scored per pass. So RNP's per-step inference cost matches its backbone, ANP or ConvCNP.

\begin{table}[!htbp]
\centering
\small
\caption{\textbf{End-to-end training cost.} Only RNP has the RL phase on top of backbone training.}
\label{tab:app-complexity}
\begin{tabular}{ll}
\toprule
Model & Training cost \\
\midrule
NP, CNP, ANP, ConvCNP, MCLNP                  & $\mathcal{O}(N B)$ \\
\textsc{ANP-Reservoir}, \textsc{ANP-Surprise} & $\mathcal{O}(N B)$ \\
R-ANP, R-ConvCNP                              & $\mathcal{O}\!\big((N + U L)\,B + U E L\, K r^2\big)$ \\
\bottomrule
\end{tabular}
\end{table}

Table~\ref{tab:app-time} reports parameter counts.

\begin{table}[!htbp]
\centering
\small
\caption{\textbf{Parameter counts}.}
\label{tab:app-time}
\begin{tabular}{lc}
\toprule
Model & Parameters \\
\midrule
ANP & 44.7K \\
R-ANP (backbone + policy/value) & 134.2K + 411.7K \\
ConvCNP & 74.9K \\
R-ConvCNP (backbone + policy/value) & 220.5K + 411.7K \\
\bottomrule
\end{tabular}
\end{table}

\textbf{Space.} Every model stores $K$ context points, each an input-output pair of dimensions $D_x$ and $D_y$, for $\mathcal{O}\!\big(K(D_x+D_y)\big)$. RNP adds only the fixed-size policy networks and, during training, an $\mathcal{O}(L K r)$ rollout buffer for the slot states, where $L$ is the rollout length. Because $K$ is bounded, both compute and memory stay constant in the stream length $t$, whereas conditioning on the full history would grow to $\mathcal{O}(t^2 r)$ compute and $\mathcal{O}\!\big(t(D_x+D_y)\big)$ memory per step.

\subsection{Additional result figures}
\label{app:results-figures}

Figure~\ref{fig:policy-behaviour} reports the learned policy's keep rate and curated-slot age distribution at $K=32$.

\begin{figure}[!htbp]
\centering
\includegraphics[width=0.95\textwidth]{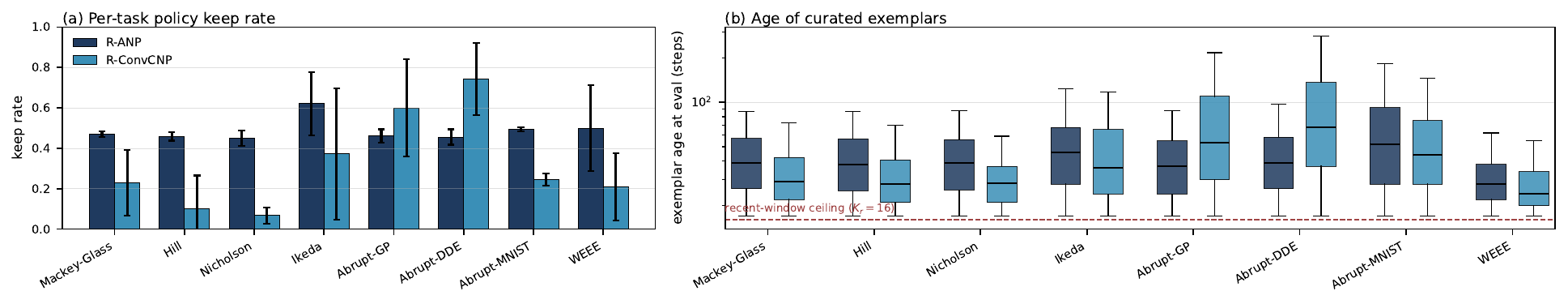}
\caption{\textbf{Policy behavior, $K=32$.}
\emph{(a)} Per-task keep rate (fraction of decisions that retain the current memory rather than insert+evict), with seed std error bars. R-ANP and R-ConvCNP converge to different strategies, and both adapt to the task. \emph{(b)} Age distribution of the curated half of the buffer (slots outside the recent FIFO window) at evaluation time, pooled across seeds (and across participants for WEEE). The dashed line marks the recent-window ceiling $K_r = 16$; medians and upper whiskers sit well above it on every task.}
\label{fig:policy-behaviour}
\end{figure}

\subsection{Gate and matched-selector ablations}
\label{app:gate}

The no-gate variant keeps R-ANP's tiered buffer, source and age annotations, and learned policy, and disables the gate of Eq.~\ref{eq:gate}. The matched-selector variant keeps R-ANP's buffer, annotations, and gated encoder, and replaces the learned policy with reservoir sampling. Table~\ref{tab:app-gate} reports both under the protocol of Table~\ref{tab:ablation}.

\begin{table}[!htbp]
\centering
\small
\caption{\textbf{Gate and selector ablations on R-ANP, time-delayed streams, $K=32$.} Tail-20\% NLL, mean $\pm$ std over 10 seeds.}
\label{tab:app-gate}
\begin{tabular}{lcccc}
\toprule
Variant & Mackey-Glass & Hill & Nicholson & Ikeda \\
\midrule
\textsc{Full (R-ANP)} & $\mathbf{-1.31 \pm 0.13}$ & $\mathbf{-1.77 \pm 0.20}$ & $\mathbf{-1.55 \pm 0.21}$ & $\mathbf{-1.96 \pm 0.12}$ \\
\textsc{No gate} & $-0.93 \pm 0.14$ & $-1.32 \pm 0.17$ & $-1.16 \pm 0.16$ & $-1.55 \pm 0.14$ \\
\textsc{Reservoir selector} & $-1.01 \pm 0.07$ & $-1.53 \pm 0.09$ & $-1.29 \pm 0.08$ & $-1.64 \pm 0.07$ \\
\bottomrule
\end{tabular}
\end{table}

\subsection{Paired significance tests}
\label{app:stats}

For each configuration RNP wins, we run a paired Wilcoxon signed-rank test over the 10 seeds against the strongest non-RNP model, and on WEEE over the 17 participants. The win is significant at $p<0.05$ in 25 of the 27 settings. The smallest margins (Hill at $K=16$, Ikeda at $K\ge 32$, and Abrupt-GP at $K=16$, each at most $0.04$ NLL) should be read as ties unless the test says otherwise.

\clearpage
\subsection{Training algorithm}
\label{app:algorithm}

Algorithm~\ref{alg:rnp} gives the full online training loop referred to in the Method
section. Equation numbers refer to the main text.

\begin{algorithm}[!htbp]
\caption{Reinforced Neural Process: training}
\label{alg:rnp}
\begin{algorithmic}[1]
\STATE \textbf{Input:} stream $(x_t, y_t)_{t \ge 1}$, NP backbone $f_\phi$, policy $\pi_\theta$ with value head $V_\theta$, rollout length $L$, lookahead offsets $\Delta$.
\STATE Initialise bounded tiered memory $\mathcal{M}_0$ as in Eq.~\ref{eq:memory-partition}.
\FOR{update $u = 1, \dots, U$}
  \STATE Collect a rollout of $L$ memory decisions.
  \FOR{decision time $t$ in the rollout}
    \STATE Obtain candidate $c_t$ from the recent FIFO queue.
    \STATE Compute candidate embedding $h_c=e_\phi(c_t)$ and memory summary
      $h_m$ using Eq.~\ref{eq:point-encoder}.
    \STATE Predict under the current memory using Eq.~\ref{eq:np-pred}.
    \STATE Build the global and slot policy states using Eqs.~\ref{eq:policy-global-state}--\ref{eq:policy-slot-state}.
    \STATE Sample action $a_t=(o_t,j_t)$ from $\pi_\theta$,
      using Eq.~\ref{eq:slot-policy} for eviction when needed.
    \STATE Apply $a_t$ to obtain chosen memory $\mathcal{M}_t^{(a)}$.
    \STATE On a buffer copy, apply the counterfactual $\bar a$: \textsc{keep} if $o_t=\textsc{insert}$, else \textsc{insert} at slot $\arg\max_j \ell_{t,j}$, giving $\mathcal{M}_t^{(\bar a)}$.
    \STATE For each $\delta\in\Delta$ with $t+\delta$ inside the training prefix, evaluate
      $(x_{t+\delta},y_{t+\delta})$ under $\mathcal{M}_t^{(a)}$ and $\mathcal{M}_t^{(\bar a)}$ using Eq.~\ref{eq:lookahead-nll}; drop the decision if no offset is valid.
    \STATE Compute reward
      $r_t \leftarrow \text{NLL}_{\text{alt}} - \text{NLL}_{\text{chosen}}$ using Eq.~\ref{eq:reward}.
  \ENDFOR
  \STATE Compute GAE advantages and returns using $\gamma$ and $\lambda$.
  \FOR{$E$ PPO epochs over minibatches}
    \STATE Update $\theta$ with the clipped PPO surrogate, value loss, and
      entropy bonus.
  \ENDFOR
\ENDFOR
\STATE \textbf{Return} $\pi_\theta$, $V_\theta$, and the adapted backbone $f_\phi$.
\end{algorithmic}
\end{algorithm}

\fi 

\end{document}